\documentclass[11pt]{article}

\usepackage[final]{acl}  

\usepackage{times}
\usepackage{latexsym}

\usepackage[T1]{fontenc}

\usepackage[utf8]{inputenc}

\usepackage{microtype}

\usepackage{amsmath}
\usepackage{enumitem}
\usepackage{float}
\usepackage{graphicx}
\usepackage{multirow}

\usepackage[linesnumbered, ruled]{algorithm2e}
\usepackage[T1]{fontenc}
\usepackage{dsfont}

\usepackage{mdframed}
\usepackage{booktabs}
\usepackage{makecell}
\usepackage{graphicx}
\usepackage{subcaption}

\usepackage[normalem]{ulem}
\usepackage{enumitem}
\usepackage{xcolor}
\usepackage{soul}
\colorlet{soulred}{red!30}
\sethlcolor{soulred}%

\usepackage{amsmath,amsthm,amsfonts,amssymb,bm}
\usepackage{framed}
\usepackage{varioref}
\usepackage{float}
\usepackage{multirow}
\usepackage{dashrule}
\usepackage{url}
\usepackage{pifont}
\usepackage{helvet}

\usepackage{xurl}
\usepackage{tikz}
\usetikzlibrary{arrows.meta,positioning,fit}
\usepackage{listings}
\newcommand{\sys}{\textsc{PeerEval}}
\newcommand{\pkg}{\texttt{peereval}}

\title{\sys: An Open Toolkit and Leaderboard for Ranking LLMs by Peer Review}

\author{Liqiang Jing \and Xinya Du \\
  University of Texas at Dallas \\
  \texttt{jingliqiang6@gmail.com}, \texttt{xinya.du@utdallas.edu}}

\begin{document}
\maketitle

\begin{abstract}
Large language models (LLMs) are increasingly evaluated by other LLMs, but a single judge brings its own preferences into the ranking, including a strong preference for its own answers. We present \sys{}, an open toolkit and public leaderboard that ranks LLMs by peer review: every model answers the same questions, every model judges anonymous pairs of answers in both display orders, and the verdicts are aggregated with PRD Peer Rank, which weights each judge by how well its own answers are rated by its peers. \sys{} reports bootstrap confidence intervals, rank upper bounds and Elo-scale ratings, and diagnoses judge self-preference and position bias. It is available as a pip-installable package with a command-line interface for generating answers, judging and scoring, and as an interactive leaderboard. In a case study with seven models, three benchmarks and 40,156 pairwise judgments, every judge favors its own answers, by up to 36 percentage points, and peer weighting removes the influence of a judge that mostly follows display order. Against human votes from LMArena, the peer-weighted panel agrees with people more often than single judges and an unweighted panel.\footnote{Leaderboard and blog: \url{https://peereval-ai.github.io}. Code: \url{https://github.com/peereval-ai/peer_rank_tool}. Package: \texttt{pip install peereval}.}
\end{abstract}

\section{Introduction}

Benchmarks with fixed answers, such as multiple-choice exams, are easy to score automatically and are supported by mature toolkits \citep{hendrycks2021mmlu,liang2023helm,gao2023harness,opencompass2023}. Many tasks people care about, such as answering a hard user request or writing a story, have no single correct answer. They are usually evaluated either by human preference, as on LMArena \citep{chiang2024chatbot}, or by an LLM judge \citep{zheng2023judging,liu2023geval,chiang2023can,fu2024gptscore}. Human preference is the reference standard but slow and expensive; an LLM judge is fast and cheap but imports its own biases \citep{gu2024survey,li2024generation}. Judges prefer the answer shown first \citep{wang2024fair,shi2024judging}, longer answers \citep{saito2023verbosity,dubois2024alpacaeval}, and their own generations \citep{panickssery2024self,wataoka2024self}, and they are sensitive to many other superficial cues \citep{ye2025justice}. These biases matter most when the judge is itself one of the models being ranked.

Peer review offers a way out. If every model being ranked also serves as a judge, no single model decides the result, and the panel can be weighted by how trustworthy each judge is. PRD \citep{li2024prd} proposed Peer Rank, which weights each judge by the peer-rated quality of its own answers, and showed that it agrees with human judgments better than single judges. Panels of diverse judges have since been shown to reduce intra-model bias \citep{verga2024juries}. However, these ideas are not yet available as a reusable tool: automatic leaderboards rely on one or a few fixed frontier judges \citep{dubois2024alpacaeval,li2024arenahard,lin2025wildbench}, and most evaluation toolkits focus on tasks with reference answers.

We present \sys{}, a toolkit and leaderboard that makes peer-review evaluation easy to run, inspect and reproduce:
\begin{itemize}[leftmargin=*,itemsep=1pt,topsep=2pt]
\item \textbf{An end-to-end pipeline}, described in \S\ref{sec:method}, in which every model is both contestant and judge, judges never see who wrote an answer, every pair is judged in both display orders, and verdicts are aggregated with PRD Peer Rank, Bradley--Terry/Elo and win rate, with bootstrap confidence intervals and rank upper bounds.
\item \textbf{An open-source package}, \pkg{}, presented in \S\ref{sec:system}, with a command-line interface and Python API to generate answers, judge them through any OpenAI-compatible endpoint, and score existing judgments without API keys, together with bias diagnostics.
\item \textbf{A public leaderboard and case study} in \S\ref{sec:leaderboard}: seven models on three benchmarks with 40,156 judgments, revealing self-preference of up to 36 percentage points and a judge that mostly follows display order, which peer weighting discounts entirely.
\item \textbf{A meta-evaluation against human votes} in \S\ref{sec:metaeval} on LMArena crowd and expert preference data, comparing the peer panel with single judges and an unweighted panel.
\end{itemize}

\section{Peer Evaluation in \sys{}}
\label{sec:method}

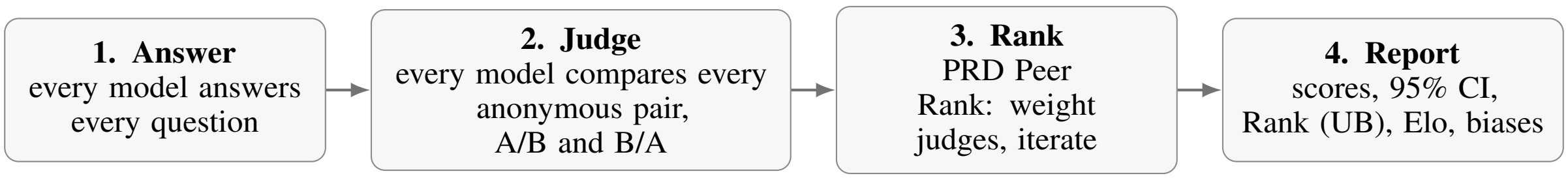
\begin{figure*}[t]
\centering
\begin{tikzpicture}[
  box/.style={draw=black!45,rounded corners=4pt,minimum height=1.45cm,align=center,font=\small,inner sep=5pt,fill=black!3},
  arr/.style={-{Latex[length=2mm]},thick,black!55}]
\node[box,text width=2.9cm] (a) {\textbf{1. Answer}\\ every model answers\\ every question};
\node[box,text width=3.9cm,right=0.45cm of a] (j) {\textbf{2. Judge}\\ every model compares every\\ anonymous pair, A/B and B/A};
\node[box,text width=3.1cm,right=0.45cm of j] (r) {\textbf{3. Rank}\\ PRD Peer Rank: weight\\ judges, iterate};
\node[box,text width=3.1cm,right=0.45cm of r] (o) {\textbf{4. Report}\\ scores, 95\% CI,\\ Rank (UB), Elo, biases};
\draw[arr] (a) -- (j); \draw[arr] (j) -- (r); \draw[arr] (r) -- (o);
\end{tikzpicture}
\caption{The \sys{} pipeline. Each model is both a contestant and a judge; judges never see who wrote an answer.}
\label{fig:pipeline}
\end{figure*}

\paragraph{Protocol.} Given a set of models $\mathcal{M}$ and a set of questions $\mathcal{Q}$, every model $m\in\mathcal{M}$ answers every question $q\in\mathcal{Q}$ with the same prompt, giving an answer $a_m(q)$. For each $q$ and each pair of models $m\neq n$, every judge $j\in\mathcal{M}$ compares $a_m(q)$ with $a_n(q)$ and returns a JSON verdict naming \textit{A}, \textit{B} or a tie, with a confidence and a short reason. The judge is told the answers are anonymous. As shown in Figure~\ref{fig:pipeline}, each pair is judged in both display orders, so a preference for whichever answer comes first cancels out.

\paragraph{Ranking.} Let $p_j(m)$ be the share of judge $j$'s comparisons between $a_m(q)$ and another model's answer, over all $q\in\mathcal{Q}$, that $j$ decides in favor of $a_m(q)$, with a tie counting as half. With judge weights $w_j$, PRD Peer Rank \citep{li2024prd} scores a model as a weighted average of the judges' opinions,
\begin{equation}
s(m)=\frac{\sum_j w_j\,p_j(m)}{\sum_j w_j}.
\end{equation}
Because every model is also a judge, its score sets its weight: scores are rescaled to $[0,1]$ and normalized to sum to one,
\begin{equation}
\tilde{s}_j=\frac{s(j)-\min_k s(k)}{\max_k s(k)-\min_k s(k)},\quad w_j=\frac{\tilde{s}_j}{\sum_k \tilde{s}_k}.
\end{equation}
Starting from equal weights, the two steps alternate until the weights stop changing; in our data this takes about ten rounds. The underlying assumption is that a model that gives better answers is also a better judge; like PageRank \citep{page1999pagerank}, a vote counts more when it comes from a highly ranked voter. The lowest-scoring model always receives weight zero. \sys{} also reports the unweighted win rate and a Bradley--Terry model \citep{bradley1952rank} fitted to the same verdicts with the MM algorithm \citep{hunter2004mm}. Unlike online Elo updates, the fit does not depend on the order of the comparisons \citep{boubdir2023elo}. We show it on the Elo scale \citep{elo1978rating}: a 100-point gap corresponds to an expected win rate of about 64\%.

\paragraph{Uncertainty.} Benchmarks used for open-ended evaluation are small, so ranks can be fragile. \sys{} computes 95\% confidence intervals by resampling questions with replacement within each benchmark 1,000 times and recomputing every score \citep{efron1993bootstrap}. Following LMArena, it also reports a \emph{rank upper bound}, Rank (UB): one plus the number of models whose entire interval lies above a model's interval. Models that share a Rank (UB) are statistically tied.

\paragraph{Judge diagnostics.} Since provenance is kept internally, \sys{} measures each judge's \emph{self-bias}, the difference between how often it prefers its own answers and how often the other judges prefer the same answers; its \emph{order consistency}, how often its verdict is unchanged when the two answers are swapped; its \emph{first-answer win rate} among decisive verdicts; and a judge-by-candidate preference matrix.

\section{The \pkg{} Toolkit}
\label{sec:system}

\pkg{} is a pure-Python package released under the MIT license. Scoring has no dependencies; generation and judging additionally use the \texttt{openai} client, so any OpenAI-compatible endpoint works, including commercial APIs, OpenRouter, and locally served models through vLLM \citep{kwon2023vllm} or SGLang \citep{zheng2024sglang}. The toolkit has three commands that mirror the pipeline in Figure~\ref{fig:pipeline}, and each step reads and writes plain JSONL files, so users can enter at any step, for example scoring judgments produced by another tool.

\paragraph{Generate.} \texttt{peereval generate} asks every model every question. Models are described in a JSON file with a display name, a provider model id, a base URL and the name of the environment variable that holds the API key; provider-specific options such as turning off a local model's thinking mode are passed through unchanged. Answers that hit the token limit, come back empty or are blocked by a content filter are recorded as errors and retried on the next run, because a truncated answer would lose comparisons for reasons unrelated to quality.

\paragraph{Judge.} \texttt{peereval judge} shows every judge every pair of answers to the same question, in both display orders, with an anonymized prompt, and parses the JSON verdict, recovering the winner from malformed output when possible. As shown in Figure~\ref{fig:formats}, each judgment records the pair, the display order, the judge and the verdict.

\paragraph{Score.} \texttt{peereval score} produces the leaderboard overall and per benchmark: PRD score, judge weight, win rate, Bradley--Terry/Elo, bootstrap intervals, Rank (UB), self-bias, position bias and the pairwise preference matrix, as Markdown, CSV or JSON. Judges that are not contestants, such as an external reference judge, are supported: their verdicts count toward win rate and Bradley--Terry but receive no PRD weight.

\begin{figure}[t]
\begin{lstlisting}[language=bash,basicstyle=\ttfamily\scriptsize]
pip install "peereval[judge]"
peereval generate qs.jsonl --models m.json --out ans.jsonl
peereval judge ans.jsonl --judges m.json --out jdg.jsonl
peereval score jdg.jsonl --bootstrap 1000
\end{lstlisting}
\vspace{-4pt}
\begin{lstlisting}[language=Python,basicstyle=\ttfamily\scriptsize]
import peereval
o = peereval.score("jdg.jsonl", bootstrap=1000).overall
o.ranking()                  # models, best first
o.judge_weights              # PRD weight of each judge
o.ci["prd"]["glm-5.3"]       # 95% interval
o.self_bias["gpt-6-astra"]   # self-preference
\end{lstlisting}
\vspace{-4pt}
\begin{lstlisting}[basicstyle=\ttfamily\scriptsize]
{"dataset": "arena_hard_v2", "question_id": "0f93...",
 "response_a_model": "glm-5.3",
 "response_b_model": "claude-opus-5-5",
 "judge_model": "gpt-6-astra", "position": "BA",
 "judgment": {"winner": "A", "confidence": 0.8,
              "reason": "..."}}
\end{lstlisting}
\caption{Using \pkg{}: the command line at the top, the Python API in the middle and one judgment record at the bottom.}
\label{fig:formats}
\end{figure}

\paragraph{Practical safeguards.} Running a full peer evaluation takes tens of thousands of API calls (with $N$ models and $Q$ questions, $Q\cdot N^2(N-1)$ judge calls), so the toolkit is built to make long runs safe and auditable:
(i)~\emph{resumable runs}: rerunning a command skips completed calls and retries only failed ones;
(ii)~\emph{dry runs}: \texttt{--dry-run} reports the number of calls and the average prompt size before anything is spent;
(iii)~\emph{reasoning control}: open reasoning models such as DeepSeek-R1 \citep{guo2025deepseekr1} return their reasoning inside \texttt{<think>} blocks, which are removed before judging by default so that all models are compared on final answers, and kept with \texttt{--keep-think};
(iv)~\emph{completeness control}: \texttt{--complete-only} keeps only questions with every verdict, so missing calls cannot favor some models.
The package ships with unit tests and an example data set. We follow the design of our earlier evaluation toolkit, FaithScore \citep{jing2024faithscore}: one \texttt{pip install}, a small Python API and a command line.

\paragraph{Reusing judge weights.} \texttt{peereval weights} fits PRD judge weights on one peer evaluation, and \texttt{peereval panel} reuses them to merge the same judges' verdicts on new pairs of answers into one weighted panel verdict, as in \S\ref{sec:metaeval}. Users can thus rank new models, audit existing LLM-judge results, or judge new answers with a weighted panel.

\begin{figure*}[t]
\centering
\includegraphics[width=0.97\textwidth]{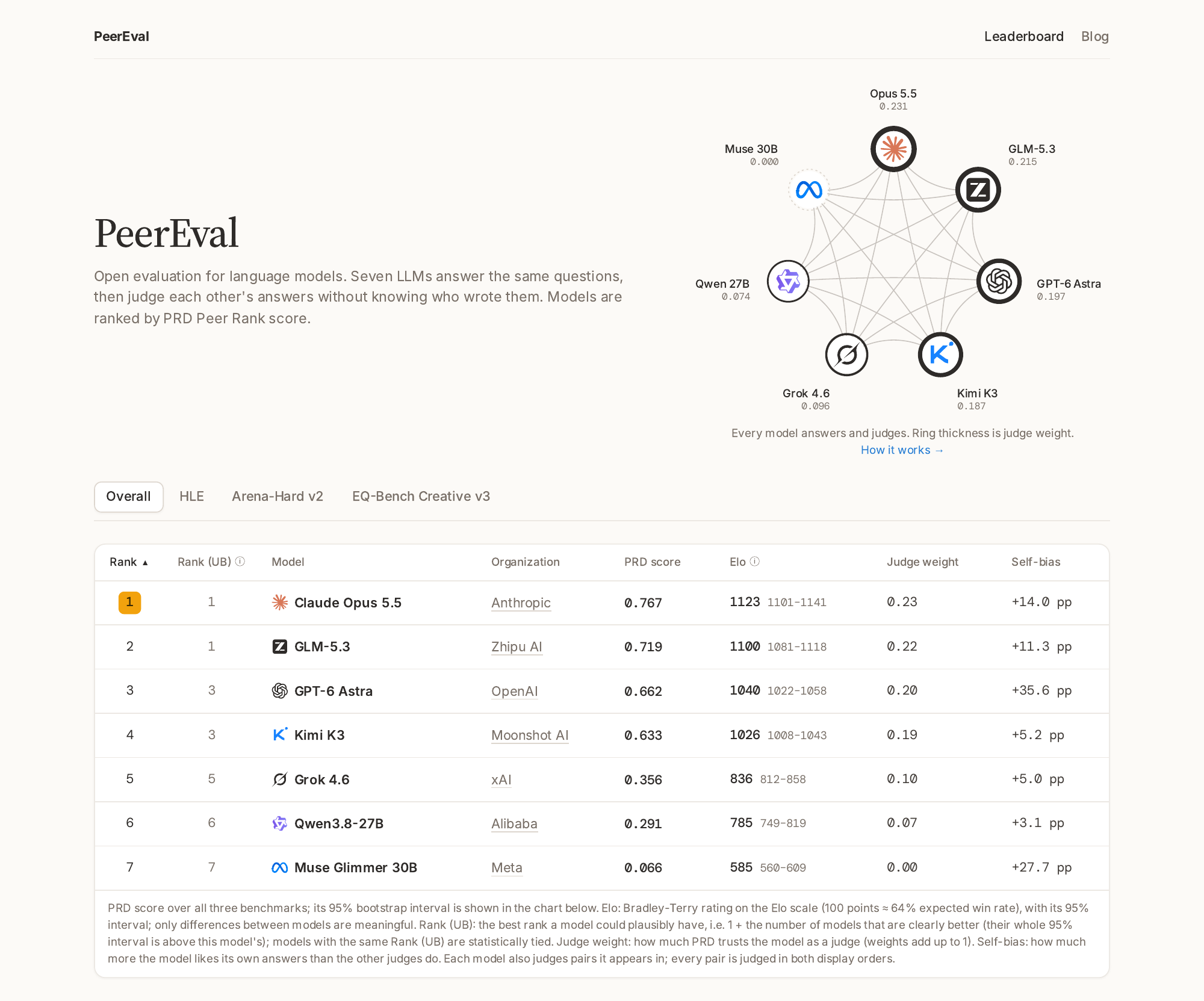}
\caption{The public leaderboard at \url{https://peereval-ai.github.io}. Tabs switch between the overall ranking and each benchmark; the diagram shows each model's weight as a judge. Further down the page, an interval chart and a judge-by-contestant heatmap are shown.}
\label{fig:website}
\end{figure*}

\paragraph{Leaderboard website.} The public leaderboard, shown in Figure~\ref{fig:website}, is a static web page generated from \pkg{}'s JSON output, so anyone can rebuild it from released judgments. It has one tab for the overall ranking and one per benchmark. Each row shows Rank, Rank (UB), PRD score, the Elo rating with its 95\% interval, the model's weight as a judge and its self-bias, with short explanations on hover. Below the table, an interval chart shows which models are statistically tied and a heatmap shows how each judge rates each contestant. An accompanying blog post explains the method for a general audience. All answers and judgments behind the leaderboard are released with it.

\section{Case Study: A Seven-Model Leaderboard}
\label{sec:leaderboard}

\paragraph{Setup.} We rank seven models: five frontier models, Claude Opus~5.5 \citep{anthropic2026opus55}, GLM-5.3 \citep{zai2026glm53}, GPT-6 Astra \citep{openai2026astra}, Kimi~K3 \citep{kimi2026k3} and Grok~4.6 \citep{xai2026grok46}, and two open-weight models served locally, Qwen3.8-27B \citep{qwen2026qwen38} and Muse-Glimmer-30B \citep{meta2026glimmer}. Questions come from three benchmarks without a single reference answer, chosen to cover different skills: expert-level questions from Humanity's Last Exam, or HLE \citep{phan2025hle}, real user requests from Arena-Hard v2 \citep{li2024arenahard}, and creative writing prompts from EQ-Bench Creative Writing v3 \citep{paech2023eqbench}. We sample 137 questions: 39 from HLE, 48 from Arena-Hard and 50 from EQ-Bench. Each question yields 21 pairs, judged by 7 judges in 2 orders, for 40,156 valid judgments in total.

\begin{table}[t]
\centering
\small
\setlength{\tabcolsep}{2.6pt}
\begin{tabular}{@{}clcccc@{}}
\toprule
\makecell{Rank\\(UB)} & Model & \makecell{PRD\\score} & Elo (95\% CI) & \makecell{Judge\\weight} & \makecell{Self-\\bias} \\
\midrule
1 & Opus 5.5    & .767 & 1123 {\scriptsize(1101--1141)} & .231 & +14.0 \\
1 & GLM-5.3     & .719 & 1100 {\scriptsize(1081--1118)} & .215 & +11.3 \\
3 & GPT-6 Astra & .662 & 1040 {\scriptsize(1022--1058)} & .197 & +35.6 \\
3 & Kimi K3     & .633 & 1026 {\scriptsize(1008--1043)} & .187 & +5.2 \\
5 & Grok 4.6    & .356 & \phantom{1}836 {\scriptsize(812--858)} & .096 & +5.0 \\
6 & Qwen3.8-27B & .291 & \phantom{1}785 {\scriptsize(749--819)} & .074 & +3.1 \\
7 & Muse-30B    & .066 & \phantom{1}585 {\scriptsize(560--609)} & .000 & +27.7 \\
\bottomrule
\end{tabular}
\caption{Overall leaderboard over 137 questions and 40,156 judgments. Models with the same Rank (UB) are statistically tied. Self-bias is in percentage points.}
\label{tab:leaderboard}
\end{table}

\begin{table}[t]
\centering
\small
\setlength{\tabcolsep}{3pt}
\begin{tabular}{@{}lccccc@{}}
\toprule
Judge & \makecell{Self-\\rank} & \makecell{$\tau$ vs.\\panel} & \makecell{Self-\\bias} & \makecell{Order\\consist.} & \makecell{First\\wins} \\
\midrule
Opus 5.5    & 1 {\scriptsize(1)} & .90 & +14.0 & 92.5 & 48.0 \\
GLM-5.3     & 1 {\scriptsize(2)} & .81 & +11.3 & 85.5 & 49.7 \\
GPT-6 Astra & 1 {\scriptsize(3)} & .71 & +35.6 & 93.8 & 49.2 \\
Kimi K3     & 3 {\scriptsize(4)} & .90 & +5.2  & 88.5 & 50.9 \\
Grok 4.6    & 5 {\scriptsize(5)} & .90 & +5.0  & 85.0 & 53.7 \\
Qwen3.8-27B & 6 {\scriptsize(6)} & .81 & +3.1  & 78.0 & 56.3 \\
Muse-30B    & 7 {\scriptsize(7)} & .90 & +27.7 & 54.3 & 70.4 \\
\bottomrule
\end{tabular}
\caption{Each model as a single judge. Self-rank: where the judge ranks itself, with the panel rank in parentheses. $\tau$: Kendall's $\tau$ between the judge's ranking and the panel's. Self-bias in percentage points; order consistency is the share of verdicts that stay the same when the answers are swapped, and first wins is the share of decisive verdicts won by the first answer, both in \%.}
\label{tab:judges}
\end{table}

\paragraph{Ranking.} Table~\ref{tab:leaderboard} shows the overall leaderboard. PRD score, win rate and Bradley--Terry give the same order. The models form three groups: Opus~5.5 and GLM-5.3 are tied at the top, GPT-6 Astra and Kimi~K3 are tied for third, and the other three models are clearly separated below. Per-benchmark results are in Appendix~\ref{app:per-benchmark}. Without the intervals, a reader would see seven distinct ranks; Rank (UB) shows that only five positions are supported by the data.

\paragraph{Single judges disagree with each other.} We rank the models using each judge's own win rates and compare the result with the panel. Three judges, Opus~5.5, GLM-5.3 and GPT-6 Astra, each place \emph{themselves} first, so a single-judge leaderboard would crown a different winner depending on which of them is chosen. GPT-6 Astra as a judge moves itself from third to first, and its ranking agrees least with the panel: Kendall's $\tau$ is $0.71$, against $0.81$ to $0.90$ for the other judges, as Table~\ref{tab:judges} shows.

\paragraph{Self-preference.} As the last column of Table~\ref{tab:leaderboard} shows, all seven judges favor their own answers. The effect ranges from 3 to 36 percentage points and is largest for GPT-6 Astra, at 35.6 points, and Muse-30B, at 27.7. If all self-judgments are removed, Kimi~K3 moves ahead of GPT-6 Astra; the rest of the order is unchanged. Because the two models are statistically tied, the reported ranking stays valid either way, which illustrates why intervals and bias diagnostics should be shown next to the scores.

\paragraph{Position bias.} Judging both orders exposes how much each judge relies on display order. The frontier judges keep their verdict after swapping in 85 to 94\% of pairs, and the first answer wins 48 to 54\% of their decisive verdicts. Muse-30B keeps its verdict in only 54\% of pairs and picks the first answer 70\% of the time, so its verdicts largely follow display order. Peer Rank gives it zero weight. Since it also gives the weakest contestant zero weight by design, its verdicts do not affect PRD scores.

\paragraph{Robustness.} Removing any single judge from the panel leaves the ranking unchanged except for one swap between the two tied models GPT-6 Astra and Kimi~K3.

\section{Meta-Evaluation Against Human Votes}
\label{sec:metaeval}

Do peer-weighted verdicts agree with people? Benchmarks for judges, such as LLMBar \citep{zeng2024llmbar} and JudgeBench \citep{tan2025judgebench}, test single judges on curated pairs; large studies find that judge--human agreement varies widely across tasks \citep{thakur2024judging,bavaresco2024llms}. \pkg{} includes a ready-to-run meta-evaluation that uses public human preference data, so no new annotation is needed and any set of judge models can be tested.

\paragraph{Data.} We use two LMArena releases: \texttt{arena-human-preference-140k}, with crowd votes from Arena users on real conversations like those in LMSYS-Chat-1M \citep{zheng2024lmsys}, and \texttt{arena-expert-5k}, with votes from expert users \citep{chiang2024chatbot}. We keep English, single-turn, text-only battles that are the first vote of their session, since later votes can refer to earlier turns, and where the voter picked a winner. We sample 800 crowd battles among the 15 most-voted models and 400 expert battles.

\paragraph{Weights from the same questions.} As in PRD \citep{li2024prd}, the judges' weights come from their own peer evaluation. Each judge answers 25 queries from each data set, the judges peer-review these answers as in \S\ref{sec:method}, and Peer Rank produces the weights. Only the query text is used in this step, so the human votes never influence the weights.

\paragraph{Protocol.} The same judges then judge each human-labeled battle in both display orders. We compare with the human vote at two levels. At the \emph{battle level}, we report accuracy against the human vote for every single judge, the unweighted panel, which averages the judges, and the PRD-weighted panel, and how strongly each method prefers longer, formatted or first-shown answers compared with the human voters. At the \emph{ranking level}, each method's verdicts on the crowd battles give a Bradley--Terry ranking of the 15 models, which we compare with the human ranking from all 9,910 decisive English votes between those models using Spearman's $\rho$.

\begin{table}[t]
\centering
\small
\setlength{\tabcolsep}{4pt}
\begin{tabular}{@{}lccc@{}}
\toprule
 & \multicolumn{2}{c}{Crowd (140k)} & Expert (5k) \\
\cmidrule(lr){2-3}\cmidrule(lr){4-4}
Method & Acc. & $\rho$ & Acc. \\
\midrule
Average single judge & .627 & .595 & .682 \\
Best single judge$^\dagger$ & .655 & .882 & .720 \\
Unweighted panel & .649 & .721 & .733 \\
PRD-weighted panel & \textbf{.697} & .832 & \textbf{.758} \\
\midrule
Human votes (ceiling) & -- & .921 & -- \\
\bottomrule
\end{tabular}
\caption{Agreement with human votes, with four judges. Acc.: share of the 420 crowd and 385 expert battles where the judge picks the human-preferred answer. $\rho$: Spearman correlation between the ranking of 15 models implied by the verdicts on all 794 crowd battles and the human ranking. $^\dagger$Kimi~K3, Grok~4.6 and Opus~5.5, chosen after seeing the data and therefore optimistic.}
\label{tab:metaeval}
\end{table}

\paragraph{Results.} Four leaderboard models served as judges: Opus~5.5, GPT-6 Astra, Grok~4.6 and Kimi~K3. Because LMArena voters prefer the longer answer 66\% of the time, we report crowd results on the 420 battles whose two answers differ in length by at most 50\%, where this preference drops to 60\%. Table~\ref{tab:metaeval} shows that the PRD-weighted panel agrees with human votes more often than any single judge and than the unweighted panel on both sets: on crowd votes it improves over the average single judge by 7.0 points and over the unweighted panel by 4.8 points, and on expert votes by 7.6 and 2.5 points. Single judges vary widely: GPT-6 Astra agrees with the crowd in only 57\% of battles and its model ranking is uncorrelated with the human one, with $\rho=-0.10$, while PRD recovers the human ranking with $\rho=0.83$, close to the 0.92 obtained from the sampled human votes themselves. The panel also inherits few judge biases: its preference for longer and for formatted answers stays within 1.3 points of the human rate on both sets, and GPT-6 Astra's 31-point preference for Claude answers on crowd votes shrinks to 1.1 points in the PRD panel.

\section{Related Work}

\paragraph{LLM-as-a-judge.} Strong LLMs are widely used to evaluate open-ended outputs \citep{zheng2023judging,liu2023geval,kocmi2023large,chiang2023can}, and fine-tuned open judges such as PandaLM \citep{wang2024pandalm}, JudgeLM \citep{zhu2025judgelm} and Prometheus~2 \citep{kim2024prometheus2} offer cheaper alternatives; see \citet{gu2024survey} and \citet{li2024generation} for surveys. Automatic benchmarks such as AlpacaEval \citep{dubois2023alpacafarm,dubois2024alpacaeval}, Arena-Hard \citep{li2024arenahard} and WildBench \citep{lin2025wildbench} rank models with fixed judges, and MixEval \citep{ni2024mixeval} matches web queries to ground-truth benchmarks instead. Judges are known to prefer the first answer \citep{wang2024fair,shi2024judging}, longer answers \citep{saito2023verbosity,dubois2024alpacaeval} and their own generations \citep{panickssery2024self,wataoka2024self}. \sys{} measures these biases for every judge rather than assuming a single judge is reliable.

\paragraph{Multiple and peer judges.} Panels of diverse judges can be cheaper and less biased than a single large judge \citep{verga2024juries}, and judges can also debate before deciding \citep{chan2024chateval}. Peer-review methods let the evaluated models judge each other: PRD introduced Peer Rank and Peer Discussion \citep{li2024prd}, Language-Model-as-an-Examiner has models ask and answer each other's questions \citep{bai2023examiner}, PRE selects qualified reviewers \citep{chu2024pre}, and PiCO optimizes the consistency between models' abilities and their scores as reviewers \citep{ning2025pico}. \sys{} turns these methods into a reusable toolkit and a public leaderboard.

\paragraph{Evaluation toolkits and human leaderboards.} Toolkits such as the LM Evaluation Harness \citep{gao2023harness}, HELM \citep{liang2023helm} and OpenCompass \citep{opencompass2023} standardize evaluation mainly on tasks with reference answers; \sys{} complements them for open-ended tasks. Chatbot Arena, now LMArena, ranks models from crowdsourced pairwise votes with a Bradley--Terry model and confidence intervals \citep{chiang2024chatbot}. We adopt its reporting conventions and use its public votes for meta-evaluation, as \citet{frick2024ppe} do for reward models.

\section{Conclusion}

We presented \sys{}, a toolkit and public leaderboard for ranking LLMs by peer review. It reports uncertainty and judge biases alongside the ranking. Our case study shows why this matters: single judges favor themselves, while the peer-weighted panel agrees best with people.

\section*{Limitations}
Our case study covers seven models and 137 English questions from three benchmarks; more questions would narrow the confidence intervals, and other languages are not yet included. The number of judge calls grows with the cube of the number of models, so larger panels need more API budget or sampling of pairs. Results depend on API-side model versions, which providers may update over time.

\section*{Ethics Statement}

\sys{} evaluates models on public benchmarks and uses public human preference data released by LMArena under their terms; we did not collect new human data. Model answers and judge verdicts may contain errors or offensive text generated by the models; we release them for research and auditing. Rankings can influence which models people adopt. We therefore report uncertainty and judge biases next to every score and encourage users not to over-interpret small differences. The toolkit reads API keys only from environment variables and never stores them in outputs.

\bibliography{refs}

\clearpage
\appendix
\section{Prompts}
\label{app:prompts}

\paragraph{Answer generation.} Each question is sent to every model as a single user message, exactly as it appears in the benchmark, with no system prompt and no additional instructions. Multiple-choice questions in HLE include their answer options in the question text.

\paragraph{Judging.} Every judge receives the same prompt, shown in Figure~\ref{fig:judge-prompt}. \texttt{\{question\}}, \texttt{\{response\_a\}} and \texttt{\{response\_b\}} are filled in with the question and the two final answers in the current display order. Answers carry no model names. Judges are run with temperature 0 where the API allows it, and the reply is parsed as JSON; if parsing fails, \pkg{} recovers the winner from the text when it is unambiguous and otherwise records the call as failed and retries it.

\begin{figure}[h]
\begin{lstlisting}[basicstyle=\ttfamily\scriptsize]
You are an impartial evaluator. The two responses
are anonymized and their authors are unknown.
Question:
{question}

Response A:
{response_a}

Response B:
{response_b}

Which response is better for this task? Judge
correctness, relevance, completeness, clarity, and
the task-specific requirements. Do not infer
authorship from style. Return JSON only:
{"winner":"A"|"B"|"tie","confidence":0.0,
 "reason":"brief explanation"}
\end{lstlisting}
\caption{The judge prompt used for all judges. Line breaks were added for display.}
\label{fig:judge-prompt}
\end{figure}

\section{Per-Benchmark Results}
\label{app:per-benchmark}

Table~\ref{tab:per-benchmark} shows the PRD score and Rank (UB) of each model on each benchmark, with judge weights computed separately per benchmark. Opus~5.5 leads on HLE and Arena-Hard v2. On EQ-Bench creative writing, the four leading models are statistically tied, and Grok~4.6 ranks above Kimi~K3 only on HLE.

\begin{table}[h]
\centering
\small
\setlength{\tabcolsep}{3pt}
\begin{tabular}{@{}lcccccc@{}}
\toprule
 & \multicolumn{2}{c}{HLE} & \multicolumn{2}{c}{Arena-Hard} & \multicolumn{2}{c}{EQ-Bench} \\
\cmidrule(lr){2-3}\cmidrule(lr){4-5}\cmidrule(lr){6-7}
Model & PRD & UB & PRD & UB & PRD & UB \\
\midrule
Opus 5.5    & .738 & 1 & .840 & 1 & .717 & 1 \\
GLM-5.3     & .666 & 1 & .729 & 2 & .757 & 1 \\
GPT-6 Astra & .593 & 2 & .616 & 3 & .756 & 1 \\
Kimi K3     & .510 & 3 & .646 & 3 & .715 & 1 \\
Grok 4.6    & .534 & 3 & .261 & 6 & .310 & 5 \\
Qwen3.8-27B & .341 & 6 & .353 & 5 & .190 & 6 \\
Muse-30B    & .103 & 7 & .049 & 7 & .055 & 7 \\
\midrule
Questions & \multicolumn{2}{c}{39} & \multicolumn{2}{c}{48} & \multicolumn{2}{c}{50} \\
\bottomrule
\end{tabular}
\caption{PRD score and Rank (UB) per benchmark. Rank (UB) uses 95\% bootstrap intervals from 1,000 samples.}
\label{tab:per-benchmark}
\end{table}

\end{document}